\documentclass[11pt]{article}

\usepackage[preprint]{acl}

\usepackage{times}
\usepackage{latexsym}
\usepackage[T1]{fontenc}
\usepackage[utf8]{inputenc}
\usepackage{inconsolata}
\usepackage{xspace}

\usepackage[export]{adjustbox}
\usepackage[ruled]{algorithm2e}
\usepackage[inline, shortlabels]{enumitem}
\usepackage[T1]{fontenc}
\usepackage{hyperref}
\usepackage{microtype}
\usepackage{pifont}
\usepackage{xcolor}
\usepackage{xurl}
\usepackage{graphicx}
\usepackage{booktabs}
\usepackage{tabularray}
\usepackage{listings}
\usepackage{amsmath, amsfonts}
\usepackage{nicefrac}

\UseTblrLibrary{booktabs}

\makeatletter
\newcommand{\ssymbol}[1]{\@fnsymbol{#1}}
\newcommand{\romanNumeral}[1]{\expandafter\@slowromancap\romannumeral #1@}
\makeatother

\usepackage{amsmath, amssymb, amsthm}
\usepackage{booktabs}
\usepackage{graphicx}
\usepackage{xcolor}
\usepackage{microtype}
\usepackage{url}
\usepackage{hyperref}
\usepackage[capitalise]{cleveref}

\newcommand{\pfc}{\textsc{PFC}}
\newcommand{\method}{\textsc{PFC-ALB}}
\newcommand{\kmax}{k_{\max}}
\newcommand{\pHalt}{p_{\text{halt}}}

\title{Where Does Capability Go? Decomposing the Cost of\\
       Compressing LLMs into Recurrent-Depth Students}

\author{
\begin{minipage}[t]{0.45\textwidth}
\centering
\textbf{Da-Yi Wu}\\
Univeristy of California, Los Angeles \\
\texttt{dywu314@ucla.edu}
\end{minipage}
\hfill
\begin{minipage}[t]{0.45\textwidth}
\centering
\textbf{Xuyang Wu}\\
Independent Researcher\\
\texttt{elviswu0306@gmail.com}
\end{minipage}
}

\begin{document}

\maketitle

\begin{abstract}
Compressing a large language model into a smaller student trades away capability, but it is rarely clear which capability is lost or why. We study this with Progressive Fold Compression~(\pfc): we distill Qwen3-4B into recurrent-depth
students that share and iterate a block of middle layers, storing 22.6\% fewer parameters. A controlled ladder of four models trained under one recipe attributes the MMLU gap, step by step, to the distillation recipe ($-25.0$pp), capacity compression from folding ($-9.2$pp), and reduced effective depth ($-11.1$pp). Near-chance natural language understanding (NLU) accuracy is not intrinsic to distillation: a full-capacity student retains 44.9\% MMLU. At equal stored parameters, folding beats an identically trained non-shared student on perplexity, and on NLU against a single run that collapses. Fold placement trades perplexity for knowledge, and NLU collapse is placement- and budget-sensitive: one placement collapses in all three seeds until the per-GPU batch, and hence the token budget, is doubled. A jointly trained halting policy lowers expected fold FLOPs by up to 48.6\% under soft-mix evaluation. Post-hoc fine-tuning on teacher reasoning traces and RL raise GSM8K from 3.9\% to 31.2\% at full capacity but to at most 8.4\% when folded, while MMLU moves by at most 3.4pp.
\end{abstract}

\section{Introduction}
\label{sec:intro}

The compute and memory costs of large language models (LLMs) scale with the number
of stored parameters and the number of FLOPs spent per generated token. Existing
compression methods address these two axes largely in isolation. Weight sharing~\citep{lan2020albert,dehghani2019universal} and structured
pruning~\citep{ma2023llmpruner,xia2024sheared} reduce stored parameters. Early-exit and
adaptive computation methods reduce per-token FLOPs by exiting early or routing tokens
around layers~\citep{calm2022,layerskip2024,raposo2024mod}. Few methods reduce both;
recursive students with early exit or token routing do~\citep{bae2025relaxed,bae2025mor}.

We use distillation-with-folding as a \emph{probe}: holding the training recipe fixed
and varying one structural factor at a time, we ask where a pretrained LLM's capability
goes when it is compressed. The student is a \textbf{Progressive Fold Compression
(\pfc{})} model, in which a contiguous block of middle layers is shared and iterated up
to $\kmax$ times. After training, many tokens (31.4\% at the KL threshold used for policy
labels) produce nearly the same output distribution after one fold iteration as after two
(self-consistency oracle), so a learned policy can halt the loop early and cut expected
fold compute at a small perplexity cost. Our main students, the four Stage~1--4 models of
\Cref{tab:main_results}, also show the tension this paper studies: they trace a clean
perplexity--compute frontier yet score near chance on multiple-choice natural language
understanding (NLU) benchmarks. We decompose this failure and relate it to stored capacity
and fold placement.

\begin{figure}[t]
  \centering
  \includegraphics[width=\linewidth]{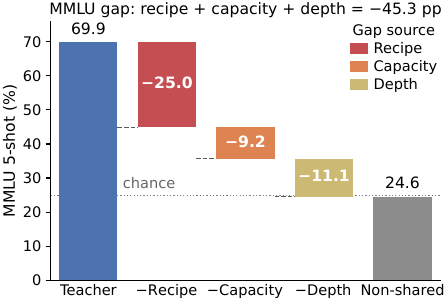}
  \caption{\textbf{Where the capability goes.} The MMLU gap from the teacher to the
           non-shared shallow student is attributed step by step (one ordering of the
           factors) to the distillation \emph{recipe} ($-25.0$pp), \emph{capacity} compression
           from folding ($-9.2$pp), and reduced effective \emph{depth} ($-11.1$pp; bounded by
           the chance floor). Each bar changes one factor of the controlled
           four-model ladder (\Cref{tab:ladder}); the full-capacity student retains
           44.9\% MMLU, so near-chance NLU is not intrinsic to distillation.}
  \label{fig:decomp}
\end{figure}

\paragraph{Contributions.} We make five main contributions:
\begin{enumerate}[leftmargin=*]
  \item \textbf{An additive ladder decomposition.} Under one recipe, the MMLU loss from
        the teacher to a non-shared shallow student splits into recipe ($-25.0$pp),
        capacity ($-9.2$pp), and depth ($-11.1$pp) steps (\Cref{fig:decomp},
        \Cref{sec:decomp}).
  \item \textbf{Folding beats an identically trained non-shared student} at matched
        stored parameters, on perplexity and on NLU against a single baseline run that
        collapses (\Cref{sec:decomp}); we do not compare with published pruning methods.
  \item \textbf{Fold position affects which capabilities survive:} the prelude/coda split
        trades perplexity for knowledge, and NLU collapse is placement- and
        budget-sensitive (\Cref{sec:fold_pos}, \Cref{app:foldgrid,app:inject}).
  \item \textbf{Adaptive loop budgeting:} a self-consistency oracle and a jointly trained
        one-layer halting policy trace a perplexity--compute frontier (up to 48.6\%
        expected fold-FLOPs saving under soft-mix evaluation; \Cref{sec:throughput}).
  \item \textbf{Recovery shrinks with stored capacity:} post-training raises GSM8K
        far more at full capacity than when folded while MMLU moves by at most 3.4pp,
        and folded students gain far less from SFT and nothing measurable from GRPO or
        teacher-in-prompt candidates~\citep{lee2026zppo} (\Cref{sec:recovery}).
\end{enumerate}

\section{Related Work}
\label{sec:related}

\paragraph{Knowledge Distillation for LLMs.}
Knowledge distillation~\citep{hinton2015distilling} transfers the soft output
distributions of a teacher model to a smaller student. For LLMs, distillation
typically targets response-level or token-level KL divergence from teacher
logits~\citep{minillm2023,distillm2024}. Our approach is closest to \textit{layer-reduction
distillation}~\citep{sanh2019distilbert,jiao2019tinybert} but shares weights across a
recurrent block instead of training smaller independent layers; \citet{bae2025relaxed}
likewise convert a pretrained Gemma 2B into a recursive ${\sim}$1B model with layer-wise
LoRA and distillation, and Mixture-of-Recursions~\citep{bae2025mor} learns per-token
recursion depths. ZPPO~\citep{lee2026zppo} keeps the teacher in the \emph{prompt} rather than the gradient and trains the
student on its own rollouts under a verifiable reward; on our students, its on-policy
premise and a teacher-in-prompt variant raise the reward on training questions but not
held-out accuracy (\Cref{app:recipe-rl,app:recovery}).

\paragraph{Recurrent-Depth and Looped Transformers.}
Weight sharing across iterations dates to Universal
Transformers~\citep{dehghani2019universal}, and learned halting to adaptive computation
time~\citep{graves2016act} and PonderNet~\citep{banino2021pondernet}. Recent work studies
looped LMs~\citep{saunshi2025looped,zhu2025ouro,melt2026}, block-wise weight sharing
in small models~\citep{liu2024mobilellm}, implicit reasoning in
recurrent-depth models~\citep{kohli2026loop}, and test-time scaling with a
prelude--recurrent--coda model trained from scratch~\citep{geiping2025latent}. Closest to
us, \citet{mcleish2025retrofitted} and \citet{koishekenov2025etd} retrofit recurrence into
pretrained LMs by looping a middle block. \pfc{} shares this layout but distills a
pretrained teacher into it, uses fold position as a controlled probe, and learns
per-token halting jointly with the fold block.

\paragraph{Layer Pruning and Depth Reduction.}
A parallel line of work reduces depth by \emph{deleting} layers:
ShortGPT~\citep{men2024shortgpt}, \citet{gromov2024deeper}, and LaCo~\citep{yang2024laco}
remove or merge redundant deep layers with modest loss, and later work recovers quality
by retraining~\citep{kim2024shortened}, a lightweight replacement
network~\citep{chen2025streamline}, or distillation~\citep{muralidharan2024minitron}. We
instead share layers and recover quality by distillation: folded layers are reused across
iterations and adapted to the teacher, and fold \emph{position} becomes a controlled
variable (\Cref{sec:fold_pos}). We also add two controls, a non-shared shallow student at
matched parameters and an unfolded 36-layer student under the same recipe, which
separate capacity, depth, and recipe (\Cref{sec:decomp}). Recurrent models that
share one block across all depths~\citep{dehghani2019universal,adaponderlm2026}, or relax
this only with per-depth LoRA~\citep{bae2025relaxed}, do not vary where the shared block
sits.

\paragraph{Adaptive Computation and Early Exit.}
Early exit~\citep{calm2022,layerskip2024} and token routing~\citep{raposo2024mod} reduce
per-token computation, and AdaPonderLM~\citep{adaponderlm2026} learns gated pondering over
a recurrent backbone. Our halting policy instead operates over fold \textit{iterations}
and is optimized jointly with the fold block through a differentiable soft mix.

\section{Method}
\label{sec:method}

\subsection{PFC Architecture}
\label{sec:arch}

\Cref{fig:arch} illustrates the full \method{} system (\pfc{} with Adaptive Loop
Budgeting). Given a pretrained transformer
with $L$ layers, we partition the layers into three segments:

\begin{figure}[t]
  \centering
  \includegraphics[width=\linewidth]{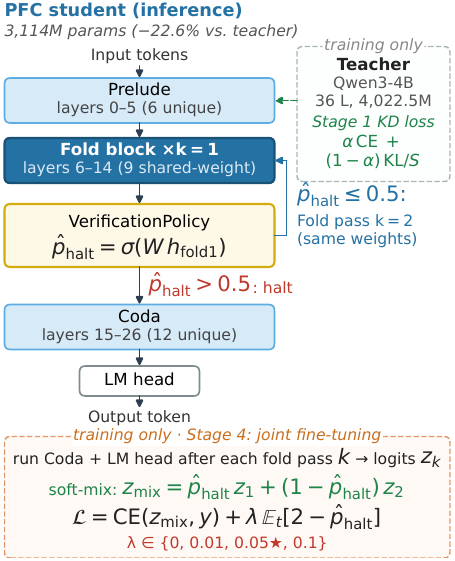}
  \caption{\textbf{PFC-ALB architecture} ($k_{\max}{=}2$). At inference, tokens flow
           through Prelude, Fold ($\times k{=}1$), VerificationPolicy, an optional second
           Fold pass ($\times k{=}2$), and Coda; the policy halts at $k{=}1$ when
           $\hat{p}_{\text{halt}}{>}0.5$ (for $k_{\max}{>}2$ it cascades after each pass
           but the last). Dashed boxes are used at training time only; in joint
           fine-tuning both passes run through the Coda and their logits are soft-mixed
           (\Cref{eq:softmix}). Reported perplexities, accuracies, and $\bar{k}$ use this
           soft-mix path (Limitations).}
  \label{fig:arch}
\end{figure}
\begin{equation}
  \begin{aligned}
  \text{Prelude} &= \text{layers}[0:p],\\
  \text{Fold}    &= \text{layers}[p:p{+}f],\\
  \text{Coda}    &= \text{layers}[p{+}f{\cdot}\kmax:L]
  \end{aligned}
  \label{eq:pfc_split}
\end{equation}
The Fold block is shared and iterated $k \leq \kmax$ times. For Qwen3-4B ($L=36$),
we set $p=6$, $f=9$, and $\kmax=2$, yielding 27 stored layers
(6 prelude + 9 fold + 12 coda; $-22.6\%$ stored parameters vs.\ the 36-layer teacher).
We write a layout as $p{+}f{\times}\kmax{+}c$, with $c$ coda layers, and call
this coda-heavy layout COD ($6{+}9{\times}2{+}12$); SYM ($9{+}9{\times}2{+}9$) and PRE
($12{+}9{\times}2{+}6$) move the fold window later.

\textbf{Weight initialization} copies original pretrained weights: the Fold block
takes the first occurrence of the folded layers (layers $p$ through $p{+}f{-}1$);
the Coda maps original layers $p{+}f{\cdot}\kmax$ through $L{-}1$ directly. Teacher
layers $p{+}f$ through $p{+}f{\cdot}\kmax{-}1$ (15--23 here) are not used; \Cref{fig:arch}
numbers the 27 stored layers in student order.

\textbf{Position embeddings} use RoPE~\citep{su2024roformer} with the same position IDs
($0\!\ldots\!S{-}1$) in every fold pass, rather than continuing the count across passes.

\subsection{Stage 1: PFC Distillation}
\label{sec:distill}

We distill the \pfc{} student from the frozen teacher using a combined cross-entropy (CE)
and KL loss:
\begin{equation}
  \begin{aligned}
  \mathcal{L} &= \alpha \cdot \mathrm{CE}(\hat{p}, y) \\
              &\quad + (1-\alpha) \cdot \frac{1}{S}\sum_{t=1}^{S}
                \mathrm{KL}\!\left(p_{\mathrm{teacher}}^{(t)} \,\Big\|\, \hat{p}^{(t)}\right)
  \end{aligned}
  \label{eq:distill_loss}
\end{equation}
where $\hat{p}$ is the student output at $k{=}\kmax$, $y$ are ground-truth tokens,
$S$ is sequence length, and $\alpha=0.5$. The $1/S$ normalization matters:
without it, the KL term, summed over the $S$ positions, outweighs the per-token CE by a
factor of $S$, and perplexity (PPL) does not recover.

Training runs on a mixture of C4~\citep{raffel2020c4} (90\%, streaming)
and MMLU/ARC training questions (10\%, shuffled), which help the student keep its
multiple-choice ability (2048-token sequences, batch 2 per GPU, 4-way DDP
on NVIDIA A100 80GB; we use the best-validation checkpoint, at step 22K, of a run
scheduled for 26K steps, ${\approx}360$M tokens; the SYM, PRE, and $k_{\max}{=}3$
variants of \Cref{tab:fold_ablation} were distilled on 2 GPUs). The controlled ladder,
capacity sweep, and fold-position grid (\Cref{sec:fold_pos,sec:decomp}) use a shorter
single-GPU variant: 15K steps, batch 2, 2048-token sequences (${\approx}61$M tokens). The Stage~1 checkpoint reaches WikiText-2 PPL $= 28.01$; Stage~4
joint fine-tuning further reduces it to 25.36 at $\lambda{=}0$ (\Cref{tab:main_results}).

\subsection{Stages 2--4: Oracle, Policy, and Joint Fine-Tuning}
\label{sec:oracle}

\textbf{Stage 2: self-consistency oracle.} The oracle halts token $t$ at the smallest
iteration $k$ whose output distribution is already within $\varepsilon$ (in KL) of the
final $\kmax$-pass distribution (\Cref{eq:oracle}, \Cref{app:alb}), i.e., the iteration
after which another fold pass barely changes the output. At
$\varepsilon{=}0.05$, 31.4\% of C4-validation tokens qualify for early halt
($k^*{=}1$; a 15.7\% maximum expected fold-FLOPs saving under a perfect oracle); at
$\varepsilon{=}0.10$, 58.7\% qualify (29.4\% maximum). We use $\varepsilon{=}0.05$ to
generate Stage-3 labels (\Cref{tab:oracle}). The oracle compares the student
with itself ($k$ vs.\ $\kmax$ passes), not with the teacher, because teacher-matching KL
would mix the student's overall PPL gap with iteration redundancy.

\textbf{Stage 3: VerificationPolicy.}
\label{sec:policy}
The policy is a single linear layer $W\in\mathbb{R}^{1\times d}$ on the hidden state
after fold iteration~1, $\pHalt^{(t)}=\sigma(W\cdot h_{\mathrm{fold1}}^{(t)})$
(\Cref{eq:policy}, \Cref{app:alb}), trained with binary cross-entropy on oracle labels
at $\varepsilon{=}0.05$ (50K C4-validation tokens). It reaches 77.6\% accuracy on a
random 20\% token split of those tokens vs.\ a 68.6\% majority-class baseline and
outperforms a Prelude-based FrontLoadedPolicy (74.9\%; policy ablation in
\Cref{tab:policy_ablation}, \Cref{app:alb}). 

\textbf{Stage 4: joint fine-tuning with a differentiable soft mix.}
\label{sec:joint}
To co-adapt policy and fold block, we jointly fine-tune both via a soft-mix forward pass
that runs the Coda and LM head after each fold pass and mixes the resulting logits $z_k$
before the softmax:
\begin{align}
  z_{\text{mix}}^{(t)} &= \pHalt^{(t)} \cdot z_{k=1}^{(t)}
                 + \bigl(1 - \pHalt^{(t)}\bigr) \cdot z_{k=2}^{(t)}
  \label{eq:softmix}\\
  \mathcal{L}_{\text{joint}} &= \mathrm{CE}(z_{\text{mix}}, y)
                               + \lambda \cdot \mathbb{E}_t\!\left[2 - \pHalt^{(t)}\right]
  \label{eq:joint_loss}
\end{align}
The efficiency term $\mathbb{E}_t[2-\pHalt^{(t)}]$ is the expected number of fold passes
per token, which we report as $\bar{k}$; minimizing it pushes $\pHalt \to 1$ (early halt).
At inference, the student halts at $k{=}1$ when $\pHalt > 0.5$. We train four models with
$\lambda \in \{0.0, 0.01, 0.05, 0.1\}$ (C4 streaming, 10K steps, sequence length 512, lr $5\mathrm{e}{-5}$; effective batch 32
on 4 GPUs for $\lambda{=}0$, 16 on 2 GPUs for $\lambda{=}0.05$ and $0.1$, and 32 then 16
from step 9K for $\lambda{=}0.01$).

\section{Experiments}
\label{sec:experiments}

\subsection{Setup}
\label{sec:setup}
\textbf{Models.} Teacher: the post-trained Qwen3-4B checkpoint~\citep{qwen3_2025} (36 layers, 4022.5M parameters,
WikiText-2 PPL=18.41). Student: \pfc{}-folded Qwen3-4B (27 stored layers, 3114.1M
parameters). All models use bfloat16. Experiments ran on NVIDIA A100 80GB and H200 141GB GPUs.

\textbf{Datasets.} Stage~1 distillation: C4~\citep{raffel2020c4} (90\%) + MMLU/ARC
(10\%; MMLU \texttt{auxiliary\_train} and official ARC \emph{train} splits). Joint
fine-tuning: C4.
PPL evaluation: WikiText-2~\citep{merity2017wikitext} test split and C4 validation
(50K tokens). NLU: MMLU~\citep{hendrycks2020mmlu} 5-shot (2000 sampled \emph{test}
examples), ARC-Easy/Challenge~\citep{clark2018arc} (0-shot, test split; recovery-stage
evaluations use a 5-shot ARC protocol after correcting a 0-shot scoring artifact that
appears only after trace SFT, \Cref{sec:recovery-method}),
HellaSwag~\citep{zellers2019hellaswag} (0-shot, first 1{,}000 validation items),
WinoGrande~\citep{sakaguchi2021winogrande} (0-shot, validation). MMLU and ARC are scored by
the log-probability of the answer letter at the final prompt position, HellaSwag and
WinoGrande by the length-normalized log-probability of each candidate continuation;
distillation-stage evaluations score every model, teacher included, without a chat
template.\footnote{No evaluated
item appears in training: the MMLU \texttt{auxiliary\_train} collection and the official
ARC train splits are disjoint from the evaluation splits, and recovery post-training
(\Cref{sec:recovery}) uses only GSM8K, ARC, and MMLU-auxiliary \emph{training} questions. Tripling the NLU fraction moves
MMLU by only $+0.15$pp (\Cref{app:recipe-data}); HellaSwag and WinoGrande, never in the
training mixture, degrade in the same pattern (\Cref{tab:nlu}); and all students share
the mixture, so relative comparisons are unaffected. ARC train and test share a
distribution ($+3.7$pp ARC-Easy from ARC-formatted data, \Cref{app:recipe-data}), so
absolute ARC accuracies are mildly flattered; MMLU's \texttt{auxiliary\_train} is unlike
its test distribution.}

\textbf{Baselines.} (i)~Teacher (Qwen3-4B, fixed depth);
(ii)~Fixed $k{=}1$ (single fold pass, no policy; upper-efficiency ceiling);
(iii)~\pfc{} student with $\lambda{=}0.0$ (policy soft-mix, no efficiency term);
(iv)~\pfc{} + VerificationPolicy at $\lambda \in \{0.01, 0.05, 0.1\}$.

\subsection{PPL and Pareto Results}

\begin{figure}[t]
  \centering
  \includegraphics[width=\linewidth]{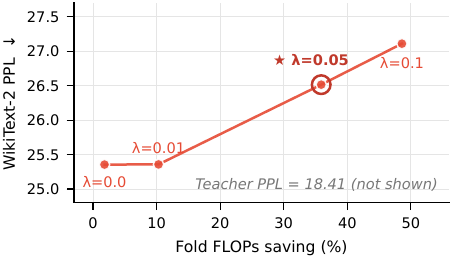}
  \caption{PPL--FLOPs frontier for \method{} across $\lambda$ (soft-mix evaluation); the
           starred point ($\lambda{=}0.05$) is the selected operating point. Teacher
           WikiText-2 PPL\,=\,18.41 (not shown; the plotted students are 7.0--8.7 PPL above
           it, \Cref{tab:main_results}).}
  \label{fig:pareto}
\end{figure}

\Cref{fig:pareto,tab:main_results} summarize the evaluation results. These results
measure language modeling and compute only; the same main students score near chance on
MMLU, ARC, and WinoGrande (\Cref{tab:nlu}, \Cref{app:tables}).

\begin{table*}[t]
  \centering
  \resizebox{\linewidth}{!}{%
  \begin{tabular}{lcccccc}
    \toprule
    Model
      & PPL WT2 $\downarrow$
      & PPL C4 $\downarrow$
      & Params (M) $\downarrow$
      & $\bar{k}$ $\downarrow$
      & Fold-FLOPs saving $\uparrow$
      & tok/s $\uparrow$ \\
    \midrule
    Teacher (Qwen3-4B)               & 18.41 & 22.71 & 4022.5 & --- & ---    & 48068 \\
    \midrule
    Fixed $k{=}1$ (no policy)        & 29.89 & 24.79 & 3114.1 & 1.000 & 50.0\% & --- \\
    \midrule
    \pfc{} student ($\lambda=0.0$)   & 25.36 & 21.92 & 3114.1 & 1.964 & 1.8\%  & 30608 \\
    \pfc{} + Policy ($\lambda=0.01$) & 25.36 & 21.91 & 3114.1 & 1.795 & 10.3\% & 30540 \\
    \textbf{\pfc{} + Policy ($\lambda=0.05$)}
                                     & \textbf{26.52} & \textbf{22.98} & \textbf{3114.1}
                                     & \textbf{1.281} & \textbf{35.9\%} & \textbf{30576} \\
    \pfc{} + Policy ($\lambda=0.1$)  & 27.11 & 23.34 & 3114.1 & 1.028 & 48.6\% & 30534 \\
    \bottomrule
  \end{tabular}}
  \caption{Main evaluation results. ``Fixed $k{=}1$'' always uses one fold pass (no
           policy; upper-efficiency ceiling). \emph{Fold-FLOPs saving} counts only the
           shared fold block relative to the two-pass ($k{=}2$) baseline; total-network
           savings are smaller, and the tok/s column (soft-mix path) understates hard-halting
           $k{=}1$ speed (both discussed in \Cref{sec:throughput}). $\bar{k}$: mean fold
           passes; WT2: WikiText-2 test. $\downarrow$/$\uparrow$: lower/higher is better;
           bold: selected operating point.}
  \label{tab:main_results}
\end{table*}

Under soft-mix evaluation the curve trades compute for perplexity smoothly: $\lambda{=}0.05$
removes 35.9\% of fold FLOPs for $+1.16$ PPL vs.\ $\lambda{=}0$, and
$\lambda{=}0.1$ nearly always halts at $k{=}1$ ($\bar{k}{=}1.028$) for 48.6\% at $+1.75$
PPL. The soft-mix PPL at $\lambda{=}0.05$ (26.52) is also lower than that of the same model forced
to $k{=}2$ (27.88): training with the efficiency term degrades the two-pass path (the $\lambda{=}0$
model scores 25.35 at $k{=}2$), and the learned mix partly compensates. The
$\lambda{\le}0.01$ students reach lower C4 perplexity than the teacher (21.9 vs.\ 22.7)
because Stage~4 fine-tunes them on C4 (the C4 set also overlaps the policy's training
tokens; see Limitations).

\subsection{Adaptive Budgeting: Oracle, Policy, and Throughput}
\label{sec:throughput}

On the Stage-1 checkpoint, the $\varepsilon{=}0.05$ oracle (\Cref{sec:oracle}) caps the
near-lossless fold-FLOPs saving at 15.7\%, yet the trained policy at $\lambda{=}0.05$
reaches 35.9\%. The efficiency term accepts a small quality cost ($+1.16$ PPL), and we
hypothesize that joint fine-tuning also shapes the fold block toward faster
self-consistency, as speculative decoding~\citep{leviathan2023fast} improves when the draft
is aligned with the target by distillation~\citep{zhou2024distillspec}; we did not re-run
the oracle after Stage~4. The policy thus picks a point on the quality--compute curve;
it does not beat the oracle at equal quality. Additional oracle and policy-design analyses are in \Cref{app:alb}.

A dedicated H200 inference microbenchmark shows
the folded student runs at 1.24$\times$ the teacher when it halts at $k{=}1$ but
0.87$\times$ (\emph{slower}) at $k{=}2$, where it still executes 36 layer-equivalents;
a net wall-clock gain appears only in the halting regime. The fold-FLOPs savings in
\Cref{tab:main_results} count the shared block only. Counting all transformer layers, the
\emph{total-network} saving is at most 25\% (full halt) and $\approx$18\% at
$\lambda{=}0.05$ (slightly less if the LM head is included), since at $k{=}2$ the fixed
Prelude and Coda account for half of the per-token layer compute. Full microbenchmark numbers and the tok/s caveat are in \Cref{app:alb}.

\subsection{Fold-Position Ablation}
\label{sec:fold_pos}

\Cref{tab:fold_ablation} (\Cref{app:foldgrid}) evaluates three layouts that fix $f{=}9$ and
$k_{\max}{=}2$ but vary the prelude/coda split (all 27 stored layers, same Stages~1--4;
Stage-1 budgets differ, \Cref{sec:distill}), plus a $k_{\max}{=}3$ variant.

Shifting layers toward the Prelude improves MMLU: SYM gains $+6.1$pp over COD
(33.4\% vs.\ 27.3\%) at only $+1.4$ WikiText-2 PPL cost. Moving further to PRE does not
help here: its MMLU is 1.8pp below SYM's (31.6\% vs.\ 33.4\%; within the 2.1pp standard error (SE) of 500
questions) at $+6.0$ PPL over COD, and SYM Pareto-dominates it on all four metrics in
\Cref{tab:fold_ablation}; the seed grid below ranks PRE above SYM on MMLU. Fold-FLOPs savings at $\lambda{=}0.05$ are
similar across layouts (32.9--37.3\%).

Increasing $k_{\max}$ to 3 (SYM$^\dagger$, bottom row) raises the fold-FLOPs saving at
$\lambda{=}0.05$ to 39.7\% with 9.7\% fewer stored parameters, at a large perplexity cost
that we do not attribute to $k_{\max}$ alone (\Cref{app:kmax3}).

\paragraph{Fold position and training stability.}
\label{sec:fold_stability}
To map fold placement finely and measure its \emph{reproducibility}, we run a
seed-controlled Stage-1 grid: five fold-window positions (prelude depth
$p\in\{3,6,9,12,15\}$, $f{=}9$, $k_{\max}{=}2$, 27 stored) $\times$ three seeds
(\Cref{app:foldgrid}). We call a run \emph{collapsed} if its MMLU is below 30\% (near
chance) and \emph{healthy} otherwise. Across non-collapsed positions, moving the fold
toward the back (a deeper prelude) raises healthy-seed MMLU ($33.5\to38.7$) while
worsening perplexity ($27.1\to31.3$), a perplexity--knowledge tradeoff; moving the window
also changes which nine teacher layers are dropped ($p{+}9$ to $p{+}17$). Collapse is
concentrated at one position rather than spread as noise: COD collapses in all three seeds
despite near-best perplexity, SYM in one, and the others in none ($4/15$), so collapse
must be controlled with seeds. Under this grid recipe, a batch-matched control
(\Cref{app:inject}) shows that doubling the per-GPU batch, and hence the distillation
tokens, prevents the COD collapse in every seed, so the collapse is not intrinsic to the
placement; COD is the most budget-sensitive placement tested. Token count alone does not
explain it: the main COD student, distilled with ${\approx}6\times$ the grid's tokens
under a different multi-GPU schedule (\Cref{sec:distill}), also collapsed
(\Cref{sec:nlu}).

\subsection{Where Capability Goes: A Capacity/Recipe/Depth Decomposition}
\label{sec:decomp}

To localize \emph{why} downstream accuracy degrades, we compare a controlled ladder of
four models trained and evaluated identically (15K-step distillation, C4 + 10\%
MMLU/ARC; no halting policy; evaluation at sequence length 512), each changing exactly
one factor (\Cref{tab:ladder}): the \textbf{teacher} (36 distinct layers); a
\textbf{36-distinct} student (36 unique layers, no folding, initialized as an exact copy
of the teacher), whose gap measures what the distillation \emph{recipe} removes; the \textbf{SYM} folded student ($9{+}9{\times}2{+}9$; 27
stored / 36 effective layers), which adds \emph{capacity} compression at fixed effective
depth; and a \textbf{non-shared} 27-layer student (27 / 27), which removes the extra
effective \emph{depth}. We use SYM, the NLU-best of the three Stage~1--4 layouts
(\Cref{sec:fold_pos}) and the symmetric layout of the capacity sweep, so the capacity
estimate is not confounded by the COD collapse; its
ladder entry is the mean of the two healthy seeds in the fold-position grid (the third
collapses, \Cref{app:foldgrid}).

\begin{table*}[t]
  \centering
  \small
  \begin{tabular}{lcccccc}
    \toprule
    Model & Stored & Eff.\ depth & PPL WT2~$\downarrow$ & MMLU & ARC-E & ARC-C \\
    \midrule
    Teacher (Qwen3-4B)   & 36 & 36 & 18.41 & 69.9\% & 94.2\% & 87.4\% \\
    36-distinct          & 36 & 36 & 25.37 & 44.9\% & 78.6\% & 64.3\% \\
    SYM (folded)         & 27 & 36 & 28.70 & $35.7{\pm}3.2$\% & $52.8{\pm}13.2$\% & $39.3{\pm}10.1$\% \\
    Non-shared           & 27 & 27 & 28.91 & 24.6\% & 25.1\% & 22.7\% \\
    \bottomrule
  \end{tabular}
  \caption{Controlled four-model ladder (identical 15K-step recipe, no halting policy,
           evaluation sequence length 512). Each row changes one factor relative to the
           row above; reading the MMLU column top-to-bottom gives the additive
           decomposition in \Cref{tab:decomp}. The SYM row is the mean of the
           two healthy seeds ($\pm$ half their difference) in the fold-position grid (\Cref{app:foldgrid}); the other
           student rows are single runs.}
  \label{tab:ladder}
\end{table*}

The steps telescope, so they sum to the total by construction; their sizes depend on
the order in which factors change and on using SYM's two healthy seeds (averaging all
three SYM seeds gives capacity $-12.9$pp and depth $-7.4$pp). \Cref{fig:decomp} shows the resulting additive MMLU decomposition (table in
\Cref{app:tables}); ARC-Easy decomposes differently (recipe $-15.6$, capacity $-25.8$,
depth $-27.7$pp): knowledge-style MMLU is dominated by the recipe, while ARC attributes
more to capacity and depth (with a large SYM seed spread, ${\pm}13.2$pp).
\textbf{Near-chance NLU is not intrinsic to distillation.} The 36-distinct student retains
44.9\% MMLU and 78.6\% ARC-Easy, far above the folded and non-shared students, and the
near-chance main students of \Cref{tab:nlu} use the collapse-prone COD placement
(\Cref{sec:fold_stability}). \textbf{At 27 stored layers, folding beats the non-shared
student we trained.} The folded SYM student (35.7\% MMLU, 52.8\% ARC-E) far exceeds the
non-shared 27-layer student (24.6\% and 25.1\%, both at chance) while also reaching lower
perplexity (28.70 vs.\ 28.91; all three SYM seeds, including the collapsed one, beat
28.91). The NLU half of this comparison is weaker than it looks: the non-shared student is
a single run whose multiple-choice answers are almost all ``A'' (its ARC scores match the
constant-``A'' base rates to within one item), so it marks a collapse rather than a graded score, and the
depth step of \Cref{tab:decomp} is bounded by the chance floor. The comparison matches
stored parameters (27) but not per-token compute (36 vs.\ 27 layer passes), and we do not
compare against published layer-pruning methods (Limitations).

\paragraph{A capacity sweep.}
Sweeping the stored budget across $\{24, 27, 30, 33, 36\}$ layers at \emph{fixed}
effective depth 36 and identical recipe, NLU degrades gradually from 36 down to 27 stored
layers (MMLU $44.9\to35.7$, ARC-Easy $78.6\to52.8$), and the single 24-layer run collapses
to chance on MMLU and ARC (MMLU 24.6\%) even though its perplexity remains moderate
(\Cref{fig:capacity}, \Cref{tab:capacity}, \Cref{app:tables}). Because the layout is
symmetric, the prelude deepens with the stored budget (6/9/12/15 layers at 24/27/30/33),
and a deeper prelude alone raises MMLU (\Cref{sec:fold_stability}), so part of this curve
may reflect placement. The $-9.2$pp capacity step
of \Cref{tab:decomp} is the $36\to27$ segment of this curve. We do not read the 24-layer
point as a hard capacity limit: it is one run, and its fold window starts at layer 6, the
placement that collapses in every seed at this token budget (\Cref{sec:fold_stability}).

\subsection{Can the Lost Capability Be Recovered?}
\label{sec:recovery}

\begin{figure}[t]
  \centering
  \includegraphics[width=\linewidth]{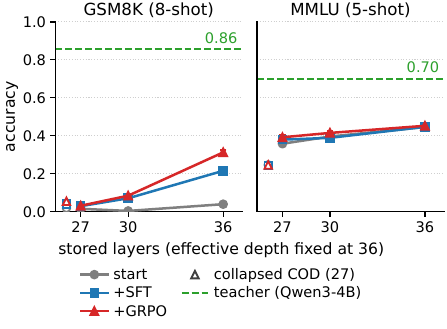}
  \caption{\textbf{Recovery shrinks with stored capacity.} GSM8K (left) recovery
           increases with stored capacity, while MMLU (right) moves by at most 3.4pp
           across stages at each capacity. Lines: start / +SFT / +GRPO
           (fold-projected); dashed line: teacher; open marker: the collapsed 27-stored
           COD student; error bars: binomial SE.}
  \label{fig:recovery}
\end{figure}

The decomposition in \Cref{sec:decomp} localizes the compression gap but leaves a
practical question open: once a student has been folded, \emph{how much of the lost
capability can post-training recover}, and does the answer depend on its capacity? We
apply one two-stage procedure to four students (the 36-distinct student, two folded
students with 30 and 27 stored layers, and the collapsed COD student with 27), with the
teacher as a ceiling. The 36-distinct and 30-stored starts are
the ladder and capacity-sweep checkpoints, re-evaluated with the recovery battery; the
collapsed start is COD grid seed~0; the 27-stored start is the main pipeline's Stage-1
SYM checkpoint, distilled longer (18K steps on 2 GPUs vs.\ 15K on one), a confound that is
\emph{conservative} for the capacity-scaling conclusion below, since that student still
recovers least. Stage~A is \emph{trace SFT} (supervised fine-tuning on reasoning traces): response-only cross-entropy on verified
Qwen3-4B chains-of-thought (3K steps, best checkpoint on held-out traces; 50\%
GSM8K~\citep{cobbe2021gsm8k} / 25\% ARC / 25\% MMLU-auxiliary). Stage~B is
GRPO~\citep{shao2024deepseekmath} on a verifiable answer-match reward (200 steps, eight
rollouts per question) on the unrolled 36-layer student, whose two copies of the shared
fold block (the \emph{fold twins}) are untied for training and then re-tied by averaging
each pair (\emph{fold projection}, \Cref{sec:recovery-method}). Every run is a
single seed; we report binomial standard errors (range in \Cref{tab:recovery}, per point
in \Cref{fig:recovery}) and read between-run differences conservatively.

\paragraph{At full capacity, recovery is procedure-selective.}
On the full-capacity 36-distinct student, the procedure moves GSM8K from near-zero to
over a third of the teacher's accuracy while leaving MMLU untouched. Trace SFT alone
adds $+17.6$pp GSM8K ($0.039{\to}0.215$; $z{=}14$) and GRPO adds a further $+9.7$pp
($z{=}5.7$), for $+27.3$pp end-to-end ($z{\approx}20$); over the same two stages MMLU
moves $+0.65$pp ($0.446{\to}0.453$), well inside evaluation-sampling noise ($z{=}0.4$; SE of the difference ${\approx}1.6$pp). At
full capacity the two axes separate (\Cref{fig:recovery}): post-training recovers
procedural execution but not stored knowledge, mirroring the perplexity--knowledge
tradeoff of \Cref{sec:fold_stability}. At 27 stored layers both move
little (GSM8K $+1.6$pp, MMLU $+3.4$pp).

\paragraph{Recovery scales with stored capacity.}
The recovered GSM8K accuracy is monotone in the stored budget, and the gaps between
students exceed evaluation-sampling noise: $0.031$ (27 stored) $<0.084$ (30) $<0.312$ (36), with the
$27{\to}30$ step $z{=}5.9$ and the $30{\to}36$ step $z{=}15.3$ (\Cref{tab:recovery}). Each
student is a single training run; the same monotone ordering already appears at
the SFT stage (2.9/7.1/21.5\%), before GRPO, although both stages build on the same
distillation run for each student. Recovery headroom thus follows the same capacity axis as the starting gap
(\Cref{tab:capacity}).

\paragraph{Capacity limits the training-target lever.}
The full-capacity recipe ablations (\Cref{app:recipe-nlu}) left the recipe gap open and
pointed to the distillation \emph{target}; the recovery ladder adds that trace SFT, a
change of training target, is strongly positive at full capacity ($+17.6$pp GSM8K) but
much weaker once the student is folded ($+6.7$pp at 30 stored, $+1.4$--$2.3$pp at 27
stored), and two further interventions at fixed folded capacity (vanilla GRPO and a
selection-style variant of ZPPO's binary candidate-included questions
(BCQ)~\citep{lee2026zppo} that keeps the teacher trace in the \emph{prompt}) move held-out
accuracy within noise (\Cref{app:recovery}), as answer-token RL does at full capacity
(\Cref{app:recipe-rl}). In our runs, recovery shrank with stored capacity. The untied-GRPO method, a suggestive single-seed fold-position effect on
recoverability, and a correction for 0-shot ARC letter-scoring are in
\Cref{app:recovery}.

\section{Discussion}
\label{sec:discussion}

\paragraph{The main students do not preserve NLU.}
\label{sec:nlu}
The main weakness of this operating point is downstream accuracy: the
$\lambda$-sweep students score near chance on MMLU, ARC, and WinoGrande, with HellaSwag
degraded but above chance (\Cref{tab:nlu}, \Cref{app:tables}). The degradation is present
at $\lambda{=}0.0$, ruling out the halting policy, and train--test leakage is ruled out
(\Cref{sec:setup}). It is already present after Stage~1 (25.4\% MMLU, 27.3\% ARC-Easy),
for reasons we have not isolated (see Limitations). Separately, capacity
($-9.2$pp MMLU) and a knowledge-agnostic recipe ($-25.0$pp) already cost even a healthy
folded student much of its NLU (\Cref{sec:decomp}). The main students therefore show a
clean PPL--FLOPs frontier and a working budgeting mechanism, but they are not usable
reasoning models; the near-chance collapse is specific to the COD placement and main
recipe, since healthy folded students retain 33.5--38.7\%
MMLU at Stage~1 (\Cref{sec:fold_stability}).

\paragraph{Closing the NLU gap.}
The decomposition ranks the levers by size. (1)~\textit{Recipe ($-25.0$pp MMLU)} is the
largest, yet three recipe changes on the 36-distinct student (tripling the NLU data
fraction, per-layer feature distillation, and on-policy RL on answer correctness) leave
held-out MMLU within noise (\Cref{app:recipe-nlu}); a trace-level target transfers
procedure but not knowledge, and much less once the student is folded (\Cref{sec:recovery}).
Knowledge-bearing distillation targets and untested optimization levers (learning rate,
batch size, $\alpha$) are left to future work.
(2)~\textit{Capacity ($-9.2$pp)}: less aggressive folding trades parameter savings for
capability, bounded by the 36-distinct student. (3)~\textit{Fold placement}: the SYM
layout gains $+6.1$pp MMLU at $+1.4$ PPL within the same stored-parameter budget
(\Cref{tab:fold_ablation}; SYM had a smaller Stage-1 token budget and a 500-question MMLU). (4)~\textit{Instruction fine-tuning}: a 2K-step
Alpaca~\citep{taori2023alpaca} SFT of an earlier C4-only student did not recover NLU and
lowered its fold-FLOPs saving ($35.7\to26.8\%$).

\section{Conclusion}
\label{sec:conclusion}

We used distillation-with-folding as a probe to ask where a pretrained LLM's capability
goes when it is compressed. A controlled four-model ladder attributes the downstream NLU
gap to recipe ($-25.0$pp MMLU), capacity ($-9.2$pp), and depth ($-11.1$pp) under one
budget-limited recipe, and a full-capacity distilled student retains 44.9\% MMLU, so
near-chance NLU is not intrinsic to distillation. At a fixed parameter budget,
sharing-and-iterating a middle block beats an identically trained non-shared student on
perplexity (and on NLU against a single collapsed run), and fold \emph{position} affects which
capabilities survive. Post-hoc recovery restores procedural capability far more at full
capacity than when folded, while the knowledge deficit persists. On this platform,
\textbf{\method{}} (\textbf{Progressive Fold Compression with Adaptive Loop Budgeting}) is
trained to halt redundant fold iterations per token, storing 22.6\% fewer parameters and
lowering expected fold FLOPs by up to 48.6\% along a $\lambda$-controlled frontier (soft-mix
evaluation), with net wall-clock gains confined to the halting regime.

\section*{Limitations}
Six limitations bound our claims. (1)~\emph{Single teacher.} All results use one
teacher, Qwen3-4B; the magnitude of the recipe/capacity/depth decomposition may be
model-specific, and replicating the ladder on a second family is the most important
follow-up. (2)~\emph{Limited replication.} Most numbers are single training runs; we
quantify run-to-run variance for the fold-position grid (\Cref{sec:fold_stability}, three
seeds per position), and the fold-collapse claim is seed-replicated at two token budgets (three COD seeds
at each, \Cref{app:inject}), which together show the variance is
non-trivial and, for some configurations, bimodal (collapse vs.\ healthy). All GRPO recovery
runs (\Cref{sec:recovery}) are single-seed, and their evaluation-sampling $z$-scores do not
capture training-seed variance. Small differences elsewhere (e.g., the $+0.15$pp
MMLU in \Cref{app:recipe-nlu}) should not be over-interpreted. (3)~\emph{Budget and recipe
dependence.} The ladder, capacity sweep, and grid share one budget-limited recipe
(${\approx}61$M tokens, learning rate $2\mathrm{e}{-4}$). At twice the per-GPU batch a folded
SYM student reaches 43.6\% MMLU (single seed, \Cref{app:inject}), close to the 36-distinct
student, so the recipe/capacity/depth step sizes are specific to this budget. The 36-distinct
student starts as an exact copy of the teacher, so the recipe step measures what our
recipe removes; untested levers include the learning rate, batch size, the CE weight
$\alpha$, and a base rather than post-trained teacher. (4)~\emph{NLU of the main students.} Healthy
fold positions retain 33.5--38.7\% MMLU at Stage~1 (\Cref{sec:fold_stability}), yet our
main COD students sit near chance on multiple-choice NLU already after Stage~1
(\Cref{sec:nlu}) despite ${\approx}6\times$ the grid's distillation tokens; we have not
isolated which difference in the main recipe (effective batch, schedule, seed) causes
it. (5)~\emph{Baselines and evaluation.} We compare folding only with an identically trained
non-shared student (one run, collapsed), not with published layer-pruning or
recursive-conversion methods. Multiple-choice accuracy is letter-scored: near-chance scores
with an almost-always-``A'' signature can reflect a degenerate answer-letter
prior~\citep{zheng2024selectors} rather than lost knowledge, and HellaSwag, scored by
continuation likelihood, degrades much less (\Cref{tab:nlu}). (6)~\emph{KV-cache and
batching.} Variable-$k$ inference across a batch requires careful KV-cache management when
different sequences halt at different iterations. This can be handled by masking
or by separate decoding queues; we leave this to future work.

Two evaluation caveats also apply. Reported perplexities, accuracies, and $\bar{k}$ come
from the soft-mix path; fold-FLOPs savings assume hard halting at the measured $\bar{k}$,
which we did not evaluate end to end. The halting policy is trained on the same 50K
C4-validation tokens that form the C4 perplexity set (a single linear layer, later
fine-tuned on C4 train), so its C4 numbers are not a held-out evaluation.

\section*{Ethical Considerations}
This work compresses a publicly released open-weight LLM and evaluates it on public
benchmarks; it involves no human subjects and releases no new data. Compressed students may
inherit the biases and failure modes of their teacher and of the training corpora (C4 is
web text and can contain offensive or personal content). Our main students score near
chance on MMLU, ARC, and WinoGrande despite a clean perplexity--FLOPs frontier
(\Cref{sec:nlu}), so they should not be used as general-purpose assistants, and perplexity
alone should not be used to certify a compressed model~\citep{jaiswal2024compressing}. The experiments required
substantial GPU compute (\Cref{sec:setup}); we report negative results (e.g.,
\Cref{app:recipe-nlu,app:inject}) partly so that others need not repeat them.

\bibliography{references}

\appendix

\section{The $k_{\max}{=}3$ Variant}
\label{app:kmax3}

Increasing $k_{\max}$ to 3 (SYM$^\dagger$, bottom row of \Cref{tab:fold_ablation}) raises
the fold-FLOPs saving at $\lambda{=}0.05$ to 39.7\% using 9.7\% fewer stored parameters, but its perplexity is much
higher (34.94 at $\lambda{=}0$ vs.\ 26.79 for SYM). Its Stage~1 was also shorter (14K steps,
warm-started from the $k_{\max}{=}2$ SYM checkpoint), so we do not attribute the gap to
$k_{\max}$ alone: $k_{\max}$ is an independent efficiency knob, but larger $k_{\max}$
likely needs its own Stage~1 and Stage~4 tuning.

\section{Recipe Ablations at Full Capacity}
\label{app:recipe-nlu}

We test three recipe changes on the 36-distinct student, the NLU data \emph{fraction}
(\Cref{app:recipe-data}), per-layer feature \emph{distillation} (\Cref{app:recipe-feat}),
and an on-policy reinforcement-learning \emph{objective} (\Cref{app:recipe-rl}), to see
whether any of them closes the $-25.0$pp recipe gap.

\subsection{NLU Data Fraction}
\label{app:recipe-data}

\Cref{sec:decomp} attributes the largest part of the NLU gap to the distillation recipe.
To probe the \emph{recipe} axis in isolation from capacity and depth, we use the
36-distinct student of \Cref{sec:decomp}: a 36-layer student with all-unique weights
(no folding; $p{=}35$, $f{=}0$, so the fold loop is a no-op), distilled with the same
objective, data, and 15K-step budget as the folded students. It removes the parameter
compression of folding, so any residual
gap to the teacher is due to the distillation \emph{recipe} rather than architecture;
because it is initialized as an exact copy of the teacher, that gap is the capability the
recipe itself removes.

On this student we vary one recipe setting: the fraction of distillation batches
drawn from MMLU-auxiliary and ARC text (the remainder from C4), from the default
$0.1$ to $0.3$. \Cref{tab:recipe-nlu} reports the result. All numbers use the same
evaluation protocol as \Cref{tab:nlu} (sequence length 512).

\begin{table*}[t]
  \centering
  \resizebox{\textwidth}{!}{%
  \begin{tabular}{lcccccc}
    \toprule
    Model (36 layers, 4022.5M) & PPL WT2~$\downarrow$ & PPL C4~$\downarrow$ & MMLU & ARC-E & ARC-C & HellaSwag \\
    \midrule
    Teacher (Qwen3-4B)            & 18.41 & 22.71 & 69.9\% & 94.2\% & 87.4\% & 48.3\% \\
    \midrule
    36-distinct, NLU frac $0.1$   & 25.37 & 23.59 & 44.9\% & 78.6\% & 64.3\% & 43.5\% \\
    36-distinct, NLU frac $0.3$   & 25.93 & 24.51 & 45.0\% & 82.3\% & 67.0\% & 42.2\% \\
    \bottomrule
  \end{tabular}}
  \caption{Effect of the NLU data fraction on the 36-distinct student.
           Raising the NLU fraction $0.1{\to}0.3$ leaves MMLU essentially unchanged
           ($+0.15$pp), modestly improves ARC ($+3.7$/$+2.7$pp), and slightly worsens
           perplexity. PPL is reported as lower-is-better; accuracies as
           higher-is-better. Teacher shown for reference.}
  \label{tab:recipe-nlu}
\end{table*}

The 36-distinct student keeps much of its NLU ability (MMLU 44.9\%, ARC-E 78.6\%), far
above the near-chance main students in \Cref{tab:nlu}, so distillation alone does not
cause the collapse. More NLU-domain text, however, does \emph{not} recover the knowledge
measured by MMLU: the $0.1{\to}0.3$ change moves MMLU by only $+0.15$pp. We attribute this
to a train/test distribution mismatch: the MMLU \texttt{auxiliary\_train} split is a
heterogeneous QA collection unlike the MMLU test distribution, whereas ARC train and
test share a distribution, consistent with the larger ARC gains ($+3.7$/$+2.7$pp). The small perplexity increase reflects the reallocation of
training budget away from C4. Increasing the \emph{volume} of in-domain text is therefore
not the recipe lever; we next test whether a richer supervision \emph{signal} is.

\subsection{Feature Distillation}
\label{app:recipe-feat}

One hypothesis is that the gap reflects \emph{how} the teacher is imitated: matching
only output logits may discard knowledge encoded in intermediate representations. We test
this on the same 36-distinct student, which is architecturally identical to the
teacher (36 distinct layers), so its hidden states align layer-for-layer. We add a per-layer
feature term to the objective,
$\mathcal{L} = \alpha\,\mathrm{CE} + (1-\alpha)\,\mathrm{KL} + \beta\,\mathcal{L}_{\text{feat}}$,
where $\mathcal{L}_{\text{feat}}$ is the mean over all 37 hidden states (embedding plus 36
layers) of the RMS-normalized MSE between student and teacher, and sweep
$\beta \in \{1, 3\}$. Everything else matches the $0.1$-fraction baseline.

\begin{table*}[t]
  \centering
  \begin{tabular}{lcccc}
    \toprule
    Model (36 layers, 4022.5M) & PPL WT2~$\downarrow$ & MMLU & ARC-E & ARC-C \\
    \midrule
    Teacher (Qwen3-4B)                 & 18.41 & 69.9\% & 94.2\% & 87.4\% \\
    \midrule
    CE${+}$KL baseline                 & 25.37 & 44.9\% & 78.6\% & 64.3\% \\
    ${+}$feature, $\beta{=}1$          & 25.35 & 42.3\% & 75.8\% & 61.7\% \\
    ${+}$feature, $\beta{=}3$          & 23.73 & 47.4\% & 78.7\% & 63.1\% \\
    \bottomrule
  \end{tabular}
  \caption{Per-layer feature distillation on the 36-distinct student.
           Feature matching improves perplexity (at $\beta{=}3$) but does not move MMLU
           significantly (both deltas vs.\ the baseline have $|z|{<}1.7$ at 2{,}000 MMLU
           examples). Same evaluation protocol as
           \Cref{tab:recipe-nlu}.}
  \label{tab:recipe-feat}
\end{table*}

The feature term improves language modeling: at $\beta{=}3$ it lowers WikiText-2
perplexity from $25.37$ to $23.73$ (and training-sequence perplexity to near the teacher's).
MMLU changes by only $-2.6$pp ($\beta{=}1$) and $+2.5$pp ($\beta{=}3$), neither significant
against evaluation-sampling noise ($z{=}{-}1.6$ and $+1.6$; SE of the difference
${\approx}1.6$pp), so richer representation matching does not reliably transfer the
knowledge MMLU measures either. It is another case of perplexity improving without
knowledge (\Cref{sec:fold_stability}). The third change keeps the data and the supervision
target and alters the training \emph{objective}.

\subsection{On-Policy Reinforcement Learning}
\label{app:recipe-rl}

ZPPO~\citep{lee2026zppo} argues that imitating a much larger teacher's logits is brittle
for small students, and that training on the student's \emph{own} outputs under a verifiable
reward, with the teacher in the prompt instead of the gradient, avoids this failure. We test
that premise in its cheapest form, without the teacher in the prompt, on the same
36-distinct student.
Multiple-choice scoring reads the log-probability of the answer-letter token at the final
prompt position (\Cref{sec:setup}); we therefore define a rollout as a single answer letter
\emph{sampled} from that distribution and a reward of $1$ if it matches the gold answer. We train
the student with group-relative policy optimization (eight rollouts per question, advantage
normalized across non-degenerate groups, no KL penalty, and no teacher response in the gradient)
on the same MMLU-auxiliary and ARC questions, then evaluate under the protocol of
\Cref{tab:recipe-nlu}.

\begin{table*}[t]
  \centering
  \begin{tabular}{lcccc}
    \toprule
    Model (36 layers, 4022.5M) & PPL WT2~$\downarrow$ & MMLU & ARC-E & ARC-C \\
    \midrule
    Teacher (Qwen3-4B)                 & 18.41 & 69.9\% & 94.2\% & 87.4\% \\
    \midrule
    CE${+}$KL baseline                 & 25.37 & 44.9\% & 78.6\% & 64.3\% \\
    ${+}$answer-token RL               & 25.64 & 45.3\% & 79.1\% & 65.9\% \\
    \bottomrule
  \end{tabular}
  \caption{On-policy answer-token RL on the 36-distinct student. The objective
           raises the sampled-answer reward on \emph{training} questions from $0.632$ (starting
           checkpoint) to $0.786$ ($+15$pp) but leaves
           held-out MMLU and ARC within evaluation-sampling noise, while perplexity drifts slightly worse.
           Same evaluation protocol as \Cref{tab:recipe-feat}.}
  \label{tab:recipe-rl}
\end{table*}

The objective is learnable: a probe on 3{,}000 training questions shows a usable signal (the
student fails while the teacher succeeds on $24\%$ of questions, and $78\%$ of rollout groups
carry non-zero advantage), and the sampled-answer reward on training questions rises by $15$pp.
Held-out NLU does not move: MMLU changes by $+0.4$pp and ARC-E by $+0.5$pp, both well within
evaluation-sampling noise (SE of the difference ${\approx}1.6$pp) and below the ARC gains of the
data-fraction change, while perplexity worsens slightly. As with the other two changes, a
training-time quantity improves without downstream knowledge. None of the three changes
closes the gap, so data coverage, supervision richness, and an on-policy objective are not
the bottleneck at this scale. We conjecture that the distillation \emph{target}, i.e., the
match between the training signal's distribution and the downstream task, matters more;
optimization settings (learning rate, batch size, $\alpha$) remain untested. This test
covers answer-token RL only; reasoning-trace RL is left to future work.

\section{Adaptive Loop Budgeting: Additional Analyses}
\label{app:alb}

This appendix reports the oracle-$k$ distribution, the policy-design ablation, and the
detailed throughput microbenchmark underlying \Cref{sec:throughput}.

The Stage~2 oracle halting criterion (\Cref{sec:oracle}) for token position $t$ is
\begin{equation}
  \begin{aligned}
  k^*(t) = \min\Big\{&k \in \{1, \ldots, \kmax\} : \\
            &\mathrm{KL}\!\left(p_{\kmax}^{(t)} \,\Big\|\, p_k^{(t)}\right) < \varepsilon\Big\},
  \end{aligned}
  \label{eq:oracle}
\end{equation}
and the Stage~3 VerificationPolicy (\Cref{sec:policy}) is the single linear layer
\begin{equation}
  \pHalt^{(t)} = \sigma\!\left(W \cdot h_{\mathrm{fold1}}^{(t)}\right),
  \qquad W \in \mathbb{R}^{1 \times d},
  \label{eq:policy}
\end{equation}
with $h_{\mathrm{fold1}}^{(t)} \in \mathbb{R}^{d}$ the hidden state at position $t$ after
the first fold pass.

\subsection{Oracle-k Analysis}

\Cref{tab:oracle} reports the self-consistency oracle distribution on the Stage~1
checkpoint.

\begin{table}[h]
  \centering
  \small
  \begin{tabular}{ccc}
    \toprule
    $\varepsilon$ & Fraction $k^*=1$ & Expected FLOPs saving \\
    \midrule
    \textbf{0.05} & \textbf{31.4\%} & \textbf{15.7\%} \\
    0.10 & 58.7\% & 29.4\% \\
    0.50 & 97.8\% & 48.9\% \\
    \bottomrule
  \end{tabular}
  \caption{Self-consistency oracle ($k^*{=}1$ fraction) and theoretical FLOPs saving
           at varying thresholds $\varepsilon$. Bold row ($\varepsilon{=}0.05$) was
           used to generate Stage~3 oracle labels.}
  \label{tab:oracle}
\end{table}

The Stage~3 policy was trained with oracle labels at $\varepsilon{=}0.05$ (15.7\%
theoretical maximum FLOPs saving; bold row in \Cref{tab:oracle}). At $\varepsilon{=}0.10$,
the theoretical maximum rises to 29.4\%.
Our trained VerificationPolicy at $\lambda{=}0.05$ reaches 35.9\% fold-FLOPs saving,
above the $\varepsilon{=}0.10$ oracle's 29.4\% bound. The oracle bound assumes
near-zero quality loss (KL below $\varepsilon$), so surpassing it trades quality: $\lambda{=}0.05$
costs $+1.16$ PPL (\Cref{tab:main_results}). Two effects may combine: the efficiency
term halts some tokens before they have converged, and joint fine-tuning may shape the fold
block toward faster self-consistency (a hypothesis; we did not re-run the oracle after
Stage~4). The policy therefore moves \emph{along} the quality--compute trade-off and does
not dominate the oracle; self-consistency measures how much the output distribution moves,
which does not by itself guarantee quality.

\subsection{Policy Design Ablation}
\label{sec:policy_ablation}

\Cref{tab:policy_ablation} compares the two policy designs trained on the same
oracle-$k$ labels at $\varepsilon{=}0.05$.

\begin{table*}[t]
  \centering
  \begin{tabular}{lccc}
    \toprule
    Policy Design & Input & Val.\ Accuracy & $\Delta$ vs.\ Baseline \\
    \midrule
    FrontLoadedPolicy & $h_{\text{prelude}}$ (after Prelude) & 74.9\% & $+6.3$pp \\
    \textbf{VerificationPolicy} & $h_{\text{fold1}}$ (after fold $k{=}1$) & \textbf{77.6\%} & $\mathbf{+9.0}$\textbf{pp} \\
    \bottomrule
  \end{tabular}
  \caption{Policy design ablation. Both variants trained on 50K C4-validation tokens
           with $\varepsilon{=}0.05$ oracle labels;
           majority-class baseline accuracy is 68.6\% (fraction of $k^*{=}2$ tokens at $\varepsilon{=}0.05$).}
  \label{tab:policy_ablation}
\end{table*}

VerificationPolicy outperforms FrontLoadedPolicy by 2.7pp, plausibly because the fold-1
hidden state carries more information than the Prelude state. The cost is one fold pass
before the decision, which any \textit{verification}-style halting needs; FrontLoadedPolicy
can allocate compute before any fold pass.

\subsection{Throughput Microbenchmark}

We measure throughput two ways, and they differ. The tok/s
column in \Cref{tab:main_results} comes from the evaluation harness, which executes the
differentiable soft-mix path (all $k_{\max}$ fold passes plus a Coda per pass); it
reflects training-time cost and therefore \emph{understates} the speed of hard-halting
inference. A dedicated inference microbenchmark on NVIDIA H200 (prefill, batch $4{\times}512$, on the
SYM Stage-1 checkpoint, which executes the same 27/36 layers as COD at $k{=}1$/$k{=}2$) is
more representative: the teacher runs at 47.1k tok/s, while the student reaches 58.2k tok/s
when it halts at $k{=}1$ (1.24$\times$ the teacher) but only 41.1k tok/s at $k{=}2$
(0.87$\times$, \emph{slower} than the teacher). The reason is structural: folding
reduces \emph{stored parameters} by 22.6\%, but at $k{=}2$ the student still executes
36 layer-equivalents, the same as the teacher, so it saves no compute there. A net
wall-clock gain appears only in the halting ($k{=}1$) regime.

\section{Full Result Tables}
\label{app:tables}
\begin{table*}[t]
  \centering
  \begin{tabular}{llc}
    \toprule
    Transition & Factor changed & $\Delta$MMLU \\
    \midrule
    Teacher $\to$ 36-distinct & distillation recipe        & $-25.0$pp \\
    36-distinct $\to$ SYM     & capacity compression       & $-9.2{\pm}3.2$pp \\
    SYM $\to$ non-shared      & effective depth            & $-11.1{\pm}3.2$pp \\
    \midrule
    \textbf{Total}            & teacher $\to$ non-shared & $\mathbf{-45.3}$\textbf{pp} \\
    \bottomrule
  \end{tabular}
  \caption{Additive decomposition of the MMLU gap from the teacher to the non-shared
           student. ARC-Easy decomposes differently (recipe $-15.6$, capacity $-25.8$,
           depth $-27.7$): knowledge-style MMLU is dominated by the recipe, whereas
           ARC attributes more to capacity and depth. The $\pm$ on the
           capacity and depth steps propagates the SYM row's half-difference
           (\Cref{tab:ladder}); the other endpoints are single runs.}
  \label{tab:decomp}
\end{table*}

\begin{figure}[h]
  \centering
  \includegraphics[width=\linewidth]{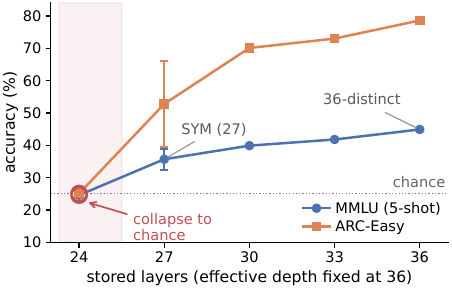}
  \caption{Capacity--NLU curve at fixed effective depth (36) and fixed recipe
           (\Cref{tab:capacity}). NLU degrades gradually from 36 to 27 stored layers,
           then the single 24-layer run collapses to chance (shaded). The single capacity step of
           \Cref{tab:decomp} is the $36\to27$ segment of this curve. Stored$=$27 is the
           SYM student of \Cref{tab:ladder} (healthy-seed mean, error
           bars $\pm$ half the difference of the two seeds); stored$=$36 is the uncompressed 36-distinct student.
           Evaluation sequence length 512, no halting policy.}
  \label{fig:capacity}
\end{figure}

This appendix collects the full result tables: the capacity sweep (\Cref{tab:capacity},
plotted in \Cref{fig:capacity}), the fold-position grid (\Cref{tab:foldability};
analysis in \Cref{app:foldgrid}), and the NLU scores of the main students (\Cref{tab:nlu},
discussed in \Cref{sec:nlu}).

\begin{table*}[t]
  \centering
  \begin{tabular}{lcccc}
    \toprule
    Stored layers & PPL WT2~$\downarrow$ & MMLU & ARC-E & ARC-C \\
    \midrule
    24            & 31.18 & 24.6\% & 25.1\% & 22.7\% \\
    27 (SYM)      & 28.70 & $35.7{\pm}3.2$\% & $52.8{\pm}13.2$\% & $39.3{\pm}10.1$\% \\
    30            & 26.87 & 39.9\% & 70.1\% & 53.2\% \\
    33            & 25.99 & 41.8\% & 73.0\% & 58.1\% \\
    36 (distinct) & 25.37 & 44.9\% & 78.6\% & 64.3\% \\
    \bottomrule
  \end{tabular}
  \caption{Capacity sweep at fixed effective depth 36 (symmetric fold layout, identical
           15K-step recipe, no halting policy, evaluation sequence length 512).
           Stored$=$27 and $=$36 are the SYM and 36-distinct anchors of
           \Cref{tab:ladder}; the SYM row is the mean ($\pm$ half-difference) of the two healthy seeds in the
           fold-position grid (\Cref{app:foldgrid}); 24/30/33 are added here. The 24-stored
           row equals the non-shared row of \Cref{tab:ladder} after rounding because both
           students answer almost always ``A'' (constant-``A'' base rates: ARC-E 25.1\%,
           ARC-C 22.7\%); both are single runs.}
  \label{tab:capacity}
\end{table*}

\begin{table*}[t]
  \centering
  \begin{tabular}{lccc}
    \toprule
    Prelude depth $p$ & MMLU (healthy) & Collapsed & PPL WT2~$\downarrow$ \\
    \midrule
    3                & $33.5\pm1.9$ & 0/3 & 27.09 \\
    6 (COD)          & --- (chance) & \textbf{3/3} & 27.46 \\
    9 (SYM)          & $35.7\pm3.2$ & 1/3 & 28.52 \\
    12 (PRE)         & $38.0\pm2.5$ & 0/3 & 30.05 \\
    15               & $38.7\pm5.5$ & 0/3 & 31.25 \\
    \bottomrule
  \end{tabular}
  \caption{Fold-position grid (3 seeds each; eval $k{=}2$, seq.\ length 512). ``Collapsed''
           counts seeds with MMLU $<30\%$ (near chance); MMLU mean$\pm$population s.d.\ is over the healthy
           seeds. PPL is the all-seed mean (low variance). COD/SYM/PRE have $p{=}6$/9/12.}
  \label{tab:foldability}
\end{table*}

\begin{table*}[t]
  \centering
  \begin{tabular}{lccccc}
    \toprule
    Model & MMLU & ARC-E & ARC-C & HellaSwag & WinoGrande \\
    \midrule
    Teacher (Qwen3-4B)               & 69.9\% & 94.2\% & 87.4\% & 48.3\% & 60.2\% \\
    \midrule
    \pfc{} student ($\lambda=0.0$)   & 27.3\% & 28.6\% & 28.2\% & 40.8\% & 51.4\% \\
    \pfc{} + Policy ($\lambda=0.01$) & 27.5\% & 28.4\% & 27.6\% & 41.3\% & 50.7\% \\
    \pfc{} + Policy ($\lambda=0.05$) & 25.1\% & 28.7\% & 26.5\% & 41.6\% & 50.1\% \\
    \pfc{} + Policy ($\lambda=0.1$)  & 25.5\% & 28.5\% & 26.1\% & 41.3\% & 50.0\% \\
    \bottomrule
  \end{tabular}
  \caption{NLU accuracy of the main ($\lambda$-sweep, COD) students. Student variants score
           near chance on MMLU and ARC (25\% for 4-choice tasks) and on
           WinoGrande (50\%, binary); HellaSwag is degraded but remains above chance.
           Degradation is consistent across $\lambda$ values.}
  \label{tab:nlu}
\end{table*}

\section{Recovery: Methodology and Additional Arms}
\label{app:recovery}
\begin{table*}[t]
  \centering
  \begin{tabular}{llcccc}
    \toprule
    Model & Stored & \multicolumn{3}{c}{GSM8K} & MMLU \\
    \cmidrule(lr){3-5}\cmidrule(lr){6-6}
          &        & start & +SFT & +GRPO & start\,/\,+SFT\,/\,+GRPO \\
    \midrule
    Teacher (Qwen3-4B) & 36 & \multicolumn{3}{c}{0.855} & 0.700 \\
    \midrule
    36-distinct        & 36 & 0.039 & 0.215 & \textbf{0.312} & 0.446\,/\,0.447\,/\,0.453 \\
    30-stored          & 30 & 0.004 & 0.071 & 0.084 & 0.396\,/\,0.389\,/\,0.415 \\
    27-stored (SYM)    & 27 & 0.015 & 0.029 & 0.031 & 0.358\,/\,0.380\,/\,0.392 \\
    \addlinespace
    collapsed COD      & 27 & 0.018 & 0.041 & 0.055 & 0.247\,/\,0.243\,/\,0.246 \\
    \bottomrule
  \end{tabular}
  \caption{Recovery ladder. GSM8K (8-shot generative, $n{=}1319$) and MMLU
           (5-shot, $n{=}2000$) across the two post-training stages. \texttt{start} is the
           distilled student before post-training; \texttt{+SFT} adds trace SFT;
           \texttt{+GRPO} adds GRPO with the fold constraint re-imposed by twin-averaging
           (the 36-distinct student has no fold twins, so its \texttt{+GRPO} row is the
           raw model). Collapsed COD is a 27-stored COD student (grid seed~0) whose NLU collapses
           at distillation time (\Cref{sec:fold_pos}); it is shown against the
           equal-capacity SYM student. Every run is a
           single seed; binomial SE at these accuracies is ${\approx}0.2$--$1.3$pp (GSM8K)
           and ${\approx}1.1$pp (MMLU). Teacher and start values are re-evaluations with this
           battery and differ from \Cref{tab:ladder,tab:capacity} by ${\le}0.3$pp.}
  \label{tab:recovery}
\end{table*}

This appendix gives the per-arm numbers for the two fixed-folded-capacity interventions
summarized in \Cref{sec:recovery}, a suggestive fold-position observation, the untied-GRPO
methodology, and an evaluation-protocol correction.

\paragraph{Two fixed-capacity interventions, each within noise.}
On the fold-projected models, vanilla GRPO adds at most $+1.4$pp GSM8K (30-stored,
$z{=}1.3$; collapsed COD, $z{=}1.6$) and $+0.2$pp on the 27-stored SYM student. The BCQ arm
is a selection-style variant of ZPPO's binary candidate-included
questions~\citep{lee2026zppo}: it shows the student the teacher's trace and its own wrong
rollout and asks it to decide and answer (ZPPO offers the candidates only as references
and adds components we omit). It mines the 27-stored SFT student's hard set (7871/10843
questions with ${\le}1/8$ correct, 97.3\% with a verified teacher trace), trains GRPO to
pick or derive the right answer, and evaluates on the \emph{original} (non-BCQ) battery.
Its training reward rises from $0.16$ to $0.70$, yet it transfers only $+0.2$pp GSM8K and
$-0.4$pp MMLU (both $<0.5$\,SE): the student learns the selection skill, but the skill
does not carry over to free generation. At full capacity, answer-token
RL~(\Cref{app:recipe-rl}) likewise added only $+0.4$pp MMLU. Free-generation GRPO and
teacher-in-prompt selection thus fail the same way at fixed folded capacity, as
answer-token RL does at full capacity.

\paragraph{A suggestive fold-position effect on recoverability.}
At equal stored capacity (27), the collapsed COD student recovers \emph{more} GSM8K than
the SYM student: $0.055$ vs.\ $0.031$ after GRPO, a $+2.4$pp gap ($z{\approx}3.0$ on
evaluation-sampling noise). We report this as
\emph{suggestive only}: both are single-seed runs, so evaluation-sampling significance cannot
separate a genuine fold-position effect from training-seed variance. If it replicates
under seed control, it would indicate that the COD fold, though it collapses NLU at
distillation time (\Cref{sec:fold_pos}), leaves more \emph{recoverable} procedural
capacity than a symmetric fold at the same budget. We leave this to future work and do
not claim it here.

\subsection{Methodology: untied GRPO with fold-constraint projection}
\label{sec:recovery-method}

A weight-shared recurrent-depth student cannot be RL-trained directly under our stack:
aliasing the two fold twins in an FSDP actor fails at the optimizer step. We instead train
the unrolled 36-layer student with the twins \emph{untied}, then re-impose the fold
constraint post hoc by averaging each twin pair back to a single shared block. We quantify
what this costs. After 200 KL-regularized GRPO steps ($\text{KL}{=}0.001$) the maximum
relative $L_2$ drift between any twin pair is $\approx1.5\times10^{-3}$ across all folded
runs, and averaging the twins back onto the constraint shifts GSM8K and MMLU by at most
$0.46$pp (median smaller, and sometimes positive) on each of the three folded ladder runs and by
$0.83$pp on the BCQ arm.\footnote{Projection
cost = (fold-projected) $-$ (untied) accuracy; the maximum over the three folded ladder runs and both
metrics is $0.46$pp (6 of 1319 GSM8K items), and $0.83$pp (11 of 1319 GSM8K items, about
1.3 standard errors) for the BCQ arm.} Untied training with twin-averaging
therefore costs at most $0.46$pp ($0.83$pp for BCQ) in our 200-step KL-regularized runs, and we report the
projection cost rather than assuming it negligible. Three GRPO runs were resumed
from their step-50 checkpoint after storage stalls; all reported models are step-200
checkpoints.

\paragraph{An evaluation-protocol correction.}
While measuring the ladder we found that 0-shot ARC letter-scoring is unreliable after
trace SFT: the fine-tuned student places ${\approx}98\%$ of its next-token mass on the
first token of its trained continuation (``\texttt{Let}'') at the 0-shot
\texttt{Answer:} position, so the A--E argmax degenerates toward a constant prediction and
returns the answer base rate (e.g.\ exactly $596/2376{=}0.251$ on ARC-Easy for a
constant-``A'' scorer). This is a scoring artifact, not forgetting: under a format-robust
5-shot protocol (exemplars ending \texttt{Answer: <letter>}, identical to the MMLU prefix)
no student loses ARC ability beyond evaluation noise from trace SFT (changes between $-0.2$ and $+2.5$pp across ARC-Easy and ARC-Challenge). We
therefore use the 5-shot ARC protocol for all recovery-stage evaluations (this appendix
and \Cref{sec:recovery}); the distillation-stage ARC numbers elsewhere in the paper keep
the original 0-shot protocol (\Cref{sec:setup}), which is unaffected because the artifact
arises only after trace SFT re-anchors the completion format. MMLU was never affected
at either stage because its 5-shot prefix already re-anchors the answer format. Under
the 5-shot protocol the collapse finding still holds: the collapsed COD student sits at
chance on ARC both before and after SFT.

\section{Fold-Position Seed Grid and Training Stability}
\label{app:foldgrid}
\begin{table*}[t]
  \centering
  \begin{tabular}{llcccc}
    \toprule
    Variant & Layout
      & \multicolumn{2}{c}{$\lambda{=}0$}
      & \multicolumn{2}{c}{$\lambda{=}0.05$} \\
    \cmidrule(lr){3-4}\cmidrule(lr){5-6}
      & & PPL WT2 $\downarrow$ & MMLU $\uparrow$
        & FLOPs saving $\uparrow$ & PPL WT2 $\downarrow$ \\
    \midrule
    COD (main) & $6{+}9{\times}2{+}12$ & \textbf{25.36} & 27.3\% & 35.9\% & \textbf{26.52} \\
    SYM        & $9{+}9{\times}2{+}9$  & 26.79 & \textbf{33.4\%} & \textbf{37.3\%} & 27.12 \\
    PRE        & $12{+}9{\times}2{+}6$ & 31.31 & 31.6\% & 32.9\% & 31.61 \\
    \midrule
    SYM$^\dagger$ ($k_{\max}{=}3$) & $9{+}6{\times}3{+}9$ & 34.94 & 30.0\% & 39.7\% & 35.42 \\
    \bottomrule
  \end{tabular}
  \smallskip\\
  \footnotesize $^\dagger$24 stored layers, 2811\,M parameters (vs.\ 27 layers / 3114\,M for the $k_{\max}{=}2$ rows).
  \caption{Fold-position ablation: varying Prelude/Coda depth with fixed $f{=}9$,
           $k_{\max}{=}2$ (top three rows) and a $k_{\max}{=}3$ variant (bottom row).
           COD is the main \method{} configuration. Both columns run the policy
           soft-mix; $\lambda{=}0$ omits the efficiency term. MMLU uses 2{,}000 questions for COD
           and 500 for SYM, PRE, and SYM$^\dagger$ (SE${\approx}2.1$pp). Bold: best
           $k_{\max}{=}2$ value per column.}
  \label{tab:fold_ablation}
\end{table*}

\begin{figure}[t]
  \centering
  \includegraphics[width=\linewidth]{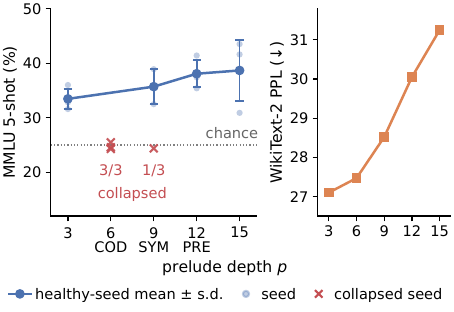}
  \caption{Prelude depth $p$ vs.\ MMLU (left; healthy-seed mean $\pm$ population s.d.,
           faint dots are individual seeds, red $\times$ are collapsed runs) and WikiText-2
           perplexity (right). A deeper prelude raises MMLU but worsens perplexity. Collapse
           is concentrated at one position: COD ($p{=}6$) collapses in all three seeds despite
           good perplexity, SYM ($p{=}9$) in one, and $p{=}3$, 12, and 15 in none. Stage-1
           distillation, evaluation sequence length 512.}
  \label{fig:foldability}
\end{figure}

This appendix expands the fold-position grid summarized in \Cref{sec:fold_pos}. The
full-pipeline comparison in \Cref{tab:fold_ablation} uses three positions trained through
Stages~1--4. To map fold placement more finely and measure its \emph{reproducibility}, we
run a controlled grid: five fold-window positions (prelude depth $p\in\{3,6,9,12,15\}$,
$f{=}9$, $k_{\max}{=}2$, 27 stored) $\times$ three random seeds, each a fresh 15K-step
Stage~1 distillation under the same recipe, evaluated at fixed $k{=}2$ without a policy
(\Cref{fig:foldability}; full table in \Cref{tab:foldability}, \Cref{app:tables}). These
Stage-1 numbers are not directly comparable to the Stage~1--4 values in
\Cref{tab:fold_ablation} (e.g., SYM averages 35.7\% MMLU over healthy seeds here vs.\ 33.4\%
after Stage~4); the comparison of interest is \emph{across positions and seeds within this
grid}. The decomposition ladder (\Cref{tab:ladder}) takes its 27-stored entry from the SYM
runs of this grid.

Fold placement induces a perplexity--knowledge tradeoff: across non-collapsed positions,
moving the fold toward the back improves MMLU ($33.5\to38.7$) while worsening perplexity
($27.1\to31.3$). Keeping more \emph{early} layers distinct (a deeper prelude) protects the
knowledge MMLU measures, whereas keeping more \emph{late} layers distinct (a deeper coda)
protects language modeling. Collapse, in turn, is concentrated at one position: COD
collapses to chance in all three seeds although its perplexity is the second-best of any
position (27.5), SYM collapses in one of three, and the other positions never collapse
(0/3 each), for a grid-wide rate of $4/15$. Collapse is therefore a real failure mode of
distilling into a folded student. Under this recipe, placements appear to differ in the
training budget they need before discriminative ability emerges, with COD the most
demanding: doubling the per-GPU batch removes the COD collapse (\Cref{app:inject}),
although the main COD student collapsed even with ${\approx}6\times$ the tokens
(\Cref{sec:nlu}). Either way, collapse must be controlled with seeds and not read from a
single run. These per-position error bars also quantify the run-to-run variance behind
the point estimates elsewhere in the paper.

\section{Input Injection and the Token-Budget Attribution}
\label{app:inject}

The fold-position grid (\Cref{app:foldgrid}) reports that the COD placement
($p{=}6$) collapses NLU to near-chance in every seed even at good perplexity. We
asked whether this collapse is an unavoidable property of that placement or an
information-routing failure that a mechanism could repair, and tested a single learned
scalar gate that re-injects the prelude output $e$ into the residual stream before each
fold pass ($h \leftarrow h + g\,e$, with a learned scalar $g$ initialized to $0$),
following recurrent-depth models that re-inject the input at every recurrent
step~\citep{bansal2022endtoend,geiping2025latent,mcleish2025retrofitted}.
The answer is negative for the mechanism but informative about the collapse:
\emph{under the grid recipe, the collapse disappears at twice the per-GPU batch (and
tokens)}.

\paragraph{Setup and the confound we had to remove.}
We trained four injection distills (three COD-position seeds, 6-layer prelude; one healthy
SYM position, 9-layer prelude) at per-GPU batch 4, everything else on the
controlled-grid recipe (15K steps, single GPU, sequence length 2048, $\alpha{=}0.5$, $\kmax{=}2$, fold$=9$,
NLU fraction $0.1$; MMLU 5-shot, $n{=}2000$). The grid runs they would be compared with,
however, were trained at per-GPU batch 2, so the injected runs saw \emph{twice the token
budget}. We therefore trained a matched control that isolates the mechanism: plain COD/SYM
at per-GPU batch 4 with injection disabled and the same seeds, steps, learning rate, and
schedule.

\paragraph{Result: doubling the per-GPU batch prevents the collapse; injection does not.}
The matched-budget plain control is healthy in all three COD seeds without injection
(MMLU $0.353/0.387/0.408$), statistically indistinguishable from the injected runs
($0.415/0.351/0.386$). Only the half-budget runs (per-GPU batch 2) collapse
($0.246/0.255/0.244$); a fresh half-budget COD run in the same codebase and environment
also collapses ($0.254$), so both sides of the budget contrast come from one pipeline.
Against its proper baseline (three seeds per side), injection has \emph{no detectable
effect}: the mean COD MMLU difference is $+0.13$\,pp (two-sample $t{=}0.05$, not
significant), and its sign flips across seeds ($+6.2$, $-3.6$, $-2.2$\,pp), with the plain
control ahead in two of three. Perplexity is identical at matched budget (WikiText-2
validation at sequence length 2048: $17.27$ vs.\ $17.27$; test at 512: $22.36$
vs.\ $22.40$). At the already-healthy SYM position, the single injected seed scores
$5.5$\,pp lower (MMLU $0.381$ vs.\ $0.436$; ARC-Easy 5-shot $0.721$ vs.\ $0.784$). Given
the ${\approx}6$\,pp seed-to-seed spread at COD, a single-seed gap of this size cannot be
separated from seed noise, so there is no evidence that injection helps the healthy
position either. The gate does learn a stable nonzero value (it rises from $0$ to
${\approx}0.31$ by step 2K and plateaus at ${\approx}2/3$ by step 8K; COD
$0.658$--$0.663$, SYM $0.688$), but this brings no capability gain over the plain
matched-budget model.

\paragraph{Position still gates the token-budget threshold.}
This negative result does not mean that fold position is irrelevant. In the fold-position
grid at half budget (per-GPU batch 2), prelude depths 3, 12, and 15 were healthy in every
seed and SYM in two of three, while COD ($p{=}6$) collapsed in all three: position sets
\emph{where} the budget threshold for collapse sits, and COD is the most budget-sensitive
placement we tested. Once the budget clears that threshold, explicit re-injection adds
nothing at COD and does not reliably help SYM.

\begin{table*}[t]
  \centering
  \begin{tabular}{lcccc}
    \toprule
    Condition (COD) & seed 0 & seed 1 & seed 2 & verdict \\
    \midrule
    plain, batch 2 (half budget) & 0.246 & 0.255 & 0.244 & collapsed 3/3 \\
    plain, batch 4 (matched control) & 0.353 & 0.387 & 0.408 & healthy 3/3 \\
    injected, batch 4 & 0.415 & 0.351 & 0.386 & healthy 3/3 \\
    \midrule
    \multicolumn{5}{p{0.7\textwidth}}{\emph{matched-budget} inject$-$plain: $\Delta$ MMLU
      $={+}0.13$\,pp (t$=0.05$, NS); gate $\to{\approx}2/3$ (no capability gain)} \\
    \multicolumn{5}{p{0.7\textwidth}}{SYM position (matched, $n{=}1$ seed): inject $0.381$ vs.\ plain
      $0.436$ ($-5.5$\,pp; within the ${\approx}6$\,pp COD seed spread)} \\
    \bottomrule
  \end{tabular}
  \caption{Injection ablation under batch-matched control. MMLU 5-shot, $n{=}2000$
           (SE ${\approx}1.1$pp). At matched token budget (per-GPU batch 4)
           plain COD is healthy in every seed \emph{without} injection; only the
           half-budget (per-GPU batch 2) anchors collapse. Injection adds no
           detectable capability (COD $\Delta{=}{+}0.13$\,pp, $t{=}0.05$, NS, $n{=}3$ seeds
           per side); the single SYM seed with injection scores $5.5$\,pp lower, within the
           ${\approx}6$\,pp COD seed spread. The budget, not the mechanism, prevents
           collapse; fold position still sets where the budget threshold sits.}
  \label{tab:injection}
\end{table*}

\paragraph{Summary.}
Under this recipe, the COD collapse in the fold-position grid reflects undertraining at
that placement: doubling the per-GPU batch (and tokens) removes it in every seed. Token
count is not the whole explanation, since the main COD student collapsed after a larger
multi-GPU distillation (\Cref{sec:nlu}). The learned re-injection gate converges to a
stable weight of ${\approx}2/3$ but brings no detectable gain over the matched-budget plain
baseline at COD and no reliable gain at SYM ($n{=}1$). We therefore report the budget
attribution as the finding and do not propose injection as a recovery mechanism.

\section{Artifacts, Licenses, and Software}
\label{app:artifacts}
We use Qwen3-4B (Apache-2.0), C4 (ODC-BY 1.0, also subject to the Common Crawl terms of
use), WikiText-2 (CC BY-SA), MMLU (MIT) including its auxiliary training set, which
aggregates ARC, OBQA, RACE, and MCTest (RACE is licensed for non-commercial research
only), ARC (CC BY-SA 4.0), HellaSwag (MIT), WinoGrande (CC-BY), GSM8K (MIT), and the
Stanford Alpaca data (CC BY-NC 4.0), all through their Hugging Face releases. Models are
trained and evaluated with PyTorch~\citep{paszke2019pytorch} and
Transformers~\citep{wolf2020transformers}; GRPO uses verl~\citep{sheng2024hybridflow} with
vLLM~\citep{kwon2023vllm} for rollouts. Evaluation uses our own scoring code
(\Cref{sec:setup}). Hyperparameters not stated elsewhere: Stage~1 learning rate
$2\mathrm{e}{-4}$ with 500 warm-up steps; trace SFT learning rate $1\mathrm{e}{-5}$, batch
8, sequence length 1024; GRPO learning rate $1\mathrm{e}{-6}$, batch 64 prompts,
low-variance KL penalty $0.001$.

\end{document}